\documentclass[11pt,letterpaper]{article}

\usepackage[left=1in,right=1in,top=0.95in,bottom=0.95in,headheight=15pt,headsep=14pt]{geometry}
\usepackage[utf8]{inputenc}
\usepackage[T1]{fontenc}
\usepackage{amsmath}
\usepackage{libertine}
\usepackage[scaled=0.86]{zi4}
\usepackage[libertine]{newtxmath}
\usepackage{microtype}
\usepackage{graphicx}
\usepackage{booktabs}
\usepackage{multirow}
\usepackage[table]{xcolor}
\usepackage{float}
\usepackage{placeins}
\usepackage{titlesec}
\usepackage{fancyhdr}
\usepackage{enumitem}
\usepackage[most]{tcolorbox}
\usepackage[font=small,labelfont={bf},labelsep=period,skip=7pt]{caption}
\usepackage{subcaption}
\usepackage{xspace}
\usepackage[numbers,sort&compress]{natbib}
\usepackage{hyperref}
\usepackage[capitalize,noabbrev]{cleveref}

\definecolor{navy}{HTML}{1A355E}
\definecolor{inkdark}{HTML}{1E293B}
\definecolor{slate}{HTML}{475569}
\definecolor{rulegray}{HTML}{CBD5E1}
\definecolor{abstractbg}{HTML}{F4F7FB}
\definecolor{abstractborder}{HTML}{D0DCEB}

\hypersetup{
  colorlinks=true,
  linkcolor=navy,
  citecolor=navy,
  urlcolor=navy,
  pdftitle={DemandKV: Learned Sparse Attention with Tiered KV Caching for LLM Serving},
  pdfauthor={Chao Fei, Panos Kalnis}
}

\titleformat{\section}{\large\bfseries\color{navy}}{\thesection}{0.65em}{}
\titlespacing*{\section}{0pt}{1.6ex plus 0.4ex minus 0.2ex}{0.75ex plus 0.15ex}
\titleformat{\subsection}{\normalsize\bfseries\color{inkdark}}{\thesubsection}{0.6em}{}
\titlespacing*{\subsection}{0pt}{1.25ex plus 0.3ex minus 0.15ex}{0.55ex plus 0.1ex}
\titleformat{\paragraph}[runin]{\normalsize\bfseries\color{inkdark}}{}{0pt}{}
\titlespacing*{\paragraph}{0pt}{1.0ex plus 0.25ex minus 0.15ex}{0.65em}

\setlist[itemize]{leftmargin=1.5em,itemsep=3pt,topsep=4pt,parsep=0pt,label=\textcolor{navy}{\textbullet}}

\renewcommand{\headrulewidth}{0.4pt}
\makeatletter
\renewcommand{\headrule}{{\color{rulegray}\hrule\@height\headrulewidth\@width\headwidth\vskip-\headrulewidth}}
\makeatother

\fancypagestyle{firstpage}{
  \fancyhf{}
  \fancyfoot[C]{\small\color{slate}\thepage}
  \renewcommand{\headrulewidth}{0pt}
}

\newcommand{\sys}{DemandKV\xspace}
\newcommand{\para}[1]{\paragraph{#1.}}

\begin{document}

\thispagestyle{firstpage}
\suppressfloats[t]

\begin{center}
  \vspace*{-1.4em}
  {\color{navy}\rule{\textwidth}{1.4pt}}\\[1.0em]
  {\LARGE\bfseries\color{inkdark}\sys: Learned Sparse Attention with Tiered KV Caching for LLM Serving\par}
  \vspace{0.85em}
  {\color{rulegray}\rule{\textwidth}{0.6pt}}\\[1.05em]
  \begin{tabular}{c@{\qquad\qquad}c}
    {\normalsize\bfseries\color{inkdark} Chao Fei} & {\normalsize\bfseries\color{inkdark} Panos Kalnis} \\[0.18em]
    \small\href{mailto:chao.fei@kaust.edu.sa}{\texttt{chao.fei@kaust.edu.sa}} & \small\href{mailto:panos.kalnis@kaust.edu.sa}{\texttt{panos.kalnis@kaust.edu.sa}}
  \end{tabular}\\[0.55em]
  {\normalsize\color{slate} King Abdullah University of Science and Technology (KAUST)}
\end{center}

\vspace{0.55em}

\begin{tcolorbox}[
  enhanced,
  colback=abstractbg,
  colframe=abstractborder,
  boxrule=0.6pt,
  arc=3pt,
  left=12pt,
  right=12pt,
  top=9pt,
  bottom=9pt
]
\noindent{\normalsize\bfseries\color{navy} Abstract}\par\vspace{0.35em}
\small
Multi-turn coding agents and tool-use workflows build up large KV caches that exceed GPU HBM and hurt both TTFT and TPOT.
Keeping or quantizing KV in HBM still grows linearly with context length and caps concurrency.
Offloading full KV to host DRAM stalls on PCIe transfers and prefix-reload evictions, while token eviction and existing sparse indexers lose accuracy on multi-turn tasks or fail on frozen models.
We present \sys, an LLM serving system that co-designs learned sparse attention with tiered KV demand paging.
\sys retains full KV losslessly in host DRAM so multi-turn history is never lost, while paging only a small active working set into GPU HBM.
Without modifying model weights, a lightweight learned router queries a compact HBM index to select only the few KV pages each step needs and reuses selections when queries barely change.
An HBM hot cache absorbs most page reads, a single CUDA Graph overlaps sparse PCIe fetches with compute, and cached host prefixes stream through HBM without evicting active requests.
Across 27B--109B full-attention dense, hybrid, and MoE models up to 227K context, \sys matches Full-KV accuracy while cutting per-request HBM by up to $6.3\times$.
On production multi-turn traces, \sys sustains up to $2.8\times$ higher request rates than vLLM and SGLang and delivers $3.3\times$--$14.2\times$ higher SLO goodput than KV-quantized and host-offloading engines.
Code will be available at \href{https://github.com/cf3i/DemandKV}{\texttt{https://github.com/cf3i/DemandKV}}.
\end{tcolorbox}

\vspace{0.4em}

\section{Introduction}
\label{sec:intro}

\begin{figure}[t]
  \centering
  \includegraphics[width=0.80\textwidth]{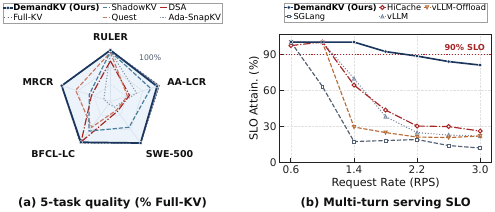}
  \caption{(a) Long-context accuracy and (b) multi-turn serving performance on Qwen3.8-27B.}
  \label{fig:intro}
\end{figure}

Repository coding agents, tool-use workflows, and interactive assistants routinely accumulate tens to hundreds of thousands of context tokens across multi-turn sessions.
Serving these workloads online requires meeting Dual-SLO latency targets~\cite{zhong2024distserve} with both low TTFT when a new turn arrives and smooth TPOT during autoregressive decoding.
Although modern LLMs adopt GQA~\cite{ainslie2023gqa}, hybrid linear-attention blocks~\cite{yang2025gated}, or MoE layers with local windows, every model retains global-attention layers whose KV cache grows linearly with context length and concurrency.
Under production multi-turn traffic, live KV working sets exceed single-GPU and even full-node HBM capacity by multiples to an order of magnitude.

Existing serving engines and sparse-attention methods are trapped in a three-way deadlock across memory capacity, interconnect bandwidth, and multi-turn accuracy.
As \cref{fig:intro}b shows, HBM-resident engines such as vLLM~\cite{kwon2023pagedattention} and SGLang~\cite{zheng2024sglang} scale KV memory linearly with context length even under KV quantization, capping concurrency and forcing arriving turns into long queues or preemption stalls.
Full-KV offloading engines~\cite{cheng2025lmcache,zheng2024sglang,qin2025mooncake} spill inactive caches to host DRAM, but dense attention forces them to stream gigabytes of KV across PCIe at roughly $75\times$ lower bandwidth than HBM.
Decode transfers saturate PCIe while reloading cached prefixes evicts active requests from HBM, causing offloading engines in \cref{fig:intro}b to collapse at the same request-rate cliff as HBM-only engines.
Meanwhile, heuristic KV eviction and sparse indexers attend to a small fixed token budget per step, yet \cref{fig:intro}a shows that methods competitive on synthetic single-turn RULER tests collapse on multi-turn dialogues and repository coding.
Permanent eviction~\cite{zhang2023h2o,li2024snapkv,feng2025adakv} drops historical tokens that later turns need again, training-free indices~\cite{tang2024quest,sun2024shadowkv} lose long-range recall, and native sparse indexers such as DSA~\cite{deepseek2025v32} fail on frozen checkpoints or position-free global layers.

We present \sys, an LLM serving system that decouples lossless full-context KV retention in host DRAM from small fixed-budget working-set execution in GPU HBM.
Two empirical properties of multi-turn generation make this decoupling effective.
Across dialogue turns, roughly half of the active distant tokens revive from previously unselected history, mandating lossless full-KV retention in host DRAM.
Within a turn, consecutive decode steps share most of their active pages, allowing a compact HBM index and a small hot cache to serve over 90\% of page reads on GPU.
Because simply pairing sparse page selection with host DRAM still attains under 25\% online Dual-SLO compliance, \sys co-designs learned retrieval on frozen models with a tiered demand-paging runtime.

For retrieval, \sys calibrates a lightweight position-decoupled router offline on unmodified weights to build a quantized HBM index $7.5\times$--$15\times$ smaller than \texttt{BF16} KV across RoPE and position-free layers.
Assigning larger page budgets to sensitive layers and compensating unselected tail values preserve Full-KV accuracy across deep models, while a query-drift gate skips index scans whenever consecutive queries barely shift.
In the runtime, keeping the master KV copy in host DRAM makes per-layer HBM hot caches clean read-only replicas that evict without PCIe writebacks, cutting per-request HBM by up to $6.3\times$ and raising active concurrency by $3.3\times$.
Constant-size page quotas keep active tensor shapes static so a single CUDA Graph executes scan skipping, GPU cache replacement, and overlapped PCIe miss fetches without CPU synchronization.
During prefill, layers reuse one fixed-size HBM staging buffer to flush new KV asynchronously and stream cached host prefixes without HBM evictions, while layer-sliced scheduling fits prefill work into decode TPOT slack.

We evaluate \sys on $4{\times}\text{H200}$ GPUs across hybrid Qwen3.8-27B, 109B MoE Llama-4-Scout, and 80-layer full-attention dense Llama-3.3-70B.
Across five long-context benchmarks up to 227K tokens, \sys with a 1K-token active budget outperforms all sparse baselines across nearly all models and benchmarks while closely matching Full-KV accuracy and skipping 33\%--47\% of online index scans.
On Mooncake production multi-turn traces~\cite{qin2025mooncake}, \sys sustains $1.7\times$--$2.8\times$ higher request rates than vLLM and SGLang at 90\% Dual-SLO attainment, delivers $3.3\times$--$14.2\times$ higher SLO goodput than KV-quantized and host-offloading baselines, and accelerates multi-turn prefix reuse by $7.9\times$--$9.0\times$ with zero HBM evictions.
In summary, this paper makes four contributions.
\begin{itemize}\setlength{\itemsep}{1.5pt}\setlength{\parskip}{0pt}\setlength{\parsep}{0pt}
  \item We characterize multi-turn HBM overflow, PCIe offloading cliffs, cross-turn token revival, and intra-turn page locality in \cref{sec:background}.
  \item We design learned sparse KV retrieval in \cref{sec:index} that achieves Full-KV accuracy and dynamic scan skipping across frozen heterogeneous models.
  \item We build a tiered demand-paging runtime in \cref{sec:runtime,sec:impl} that unifies hot-cached decode, zero-eviction prefix streaming, and layer-sliced Dual-SLO scheduling without CPU synchronization.
  \item We evaluate across 27B--109B models and production multi-turn traces in \cref{sec:eval}, demonstrating lossless quality and multi-fold SLO goodput gains.
\end{itemize}

\section{Background and Motivation}
\label{sec:background}

\subsection{Multi-Turn KV Capacity Wall and the Offloading Cliff}
\label{sec:bg_wall}

\begin{figure}[t]
  \centering
  \includegraphics[width=0.80\textwidth]{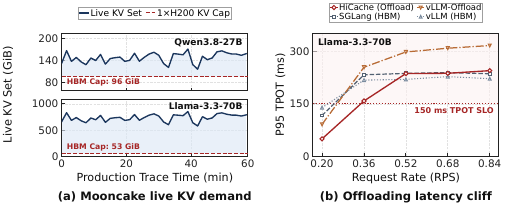}
  \caption{(a) Live KV memory demand and (b) decode tail latency under the Mooncake trace.}
  \label{fig:mot_wall}
\end{figure}

Even when modern LLMs combine GQA~\cite{ainslie2023gqa} with linear-attention~\cite{yang2025gated} or local-window layers, their global-attention layers still consume 48--320\,KiB of \texttt{BF16} KV per token across 27B--109B models.
Replaying a 60-minute Mooncake production conversation trace~\cite{qin2025mooncake} with 52.9\% prefix block reuse in \cref{fig:mot_wall}a shows that these live multi-turn KV working sets continuously overflow GPU HBM.
Even after deduplicating shared prefixes, median live KV demand reaches 145\,GiB on hybrid Qwen3.8-27B and 726\,GiB on dense Llama-3.3-70B, whereas a 141\,GiB H200 GPU leaves only 96\,GiB and 53\,GiB for KV after reserving model weights and runtime buffers.
Live demand exceeds single-GPU capacity throughout the entire trace and surpasses even an entire $4{\times}\text{H200}$ node's aggregate KV HBM by over $3.4\times$ on Llama-3.3-70B, outgrowing HBM even under $2\times$ \texttt{FP8} KV quantization.
HBM-resident engines such as vLLM~\cite{kwon2023pagedattention} and SGLang~\cite{zheng2024sglang} must therefore stall arriving turns in admission queues or preempt active requests, making host DRAM retention mandatory.

Simply offloading and reloading full KV caches over PCIe, however, trades the HBM capacity wall for a bandwidth cliff in \cref{fig:mot_wall}b.
PCIe Gen5 $\times 16$ provides roughly 64\,GB/s unidirectional peak bandwidth, about $75\times$ lower than HBM3e at 4.8\,TB/s, while a single 60K Llama-3.3-70B request holds 18.9\,GB of \texttt{BF16} KV.
Streaming full KV during decode takes over a hundred milliseconds per step and quickly saturates PCIe under batching, whereas bulk-reloading gigabytes of cached prefixes into saturated HBM evicts active requests and triggers thrashing.
Consequently, full-KV offloading engines SGLang-HiCache~\cite{zheng2024sglang} and vLLM-Offload~\cite{kwon2023pagedattention,cheng2025lmcache} breach the 150\,ms P95 TPOT SLO on Llama-3.3-70B from 0.36\,RPS onward, performing no better than HBM-only engines.
Multi-turn KV caches must reside in host DRAM, yet execution cannot transfer full KV histories across PCIe.

\subsection{Empirical Opportunities for Demand-Paged KV}
\label{sec:bg_obs}

\begin{figure}[t]
  \centering
  \includegraphics[width=0.84\textwidth]{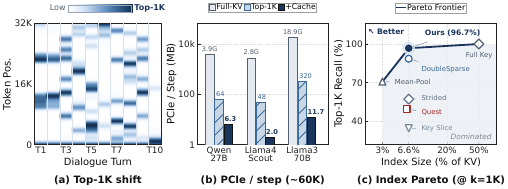}
  \caption{(a) Shift of active attention positions across dialogue turns, (b) per-request decode PCIe traffic under full-KV transfer, cold sparse fetching, and HBM hot caching, and (c) attention recall versus index size on Qwen3.8-27B.}
  \label{fig:mot_obs}
\end{figure}

Within a single decode step, the top-1K tokens capture 91.5\% of full-sequence attention weight, tempting permanent eviction methods~\cite{xiao2024streamingllm,zhang2023h2o,li2024snapkv,feng2025adakv} to discard low-score tokens after earlier turns.
Tracking a 10-turn Qwen3.8-27B dialogue from 33K to 90K tokens in \cref{fig:mot_obs}a reveals that active distant positions migrate substantially across turns, with 48.5\%--60.6\% of top-1K historical tokens in turns 2--10 reviving from positions unselected in turn~1.
Because deleted tokens cannot be recovered on later turns, permanent eviction loses more than 70 accuracy points on multi-turn retrieval.
Preserving multi-turn quality therefore requires keeping lossless full-context KV in host DRAM while paging only the active working set into GPU HBM.

As the \texttt{Top-1K} bars in \cref{fig:mot_obs}b show, fetching 1K sparse tokens cold from host DRAM on every decode step~\cite{lee2024infinigen} still transfers 48--320\,MB per request at 60K context and leaves batched decode bottlenecked on PCIe.
Within a single turn, however, consecutive decode steps share 65.1\%--83.8\% of their active 4-token pages across our three models.
Caching active pages in an HBM hot cache sized at $3\times$--$4\times$ the 1K budget absorbs 90.6\%--96.5\% of page reads and reduces PCIe traffic in the \texttt{+Cache} bars of \cref{fig:mot_obs}b to 2.0--11.7\,MB per step, three orders of magnitude below Full-KV.
This high step-to-step overlap also implies that page rankings change slowly across most adjacent steps, creating an opportunity to skip redundant per-step index scans.

Identifying active pages without touching host DRAM requires a compact HBM index.
\Cref{fig:mot_obs}c exposes a sharp recall--footprint trade-off on Qwen3.8-27B where keeping full \texttt{BF16} keys consumes 50\% of the Full-KV footprint and forfeits most HBM savings.
Compressing the index to 3.1\%--6.6\% of Full-KV via training-free heuristics hurts recall, with Quest~\cite{tang2024quest} dropping to 49.6\% and DoubleSparse~\cite{yang2024doublesparse} to 88.6\% normalized top-1K recall at a 6.6\% footprint.
By contrast, calibrating a lightweight learned projection router on the frozen checkpoint achieves 96.7\% top-1K recall at the same 6.6\% footprint, showing compact, high-recall HBM indexing works without modifying backbone weights.

\section{\sys Overview}
\label{sec:overview}

\begin{figure}[t]
  \centering
  \includegraphics[width=\textwidth]{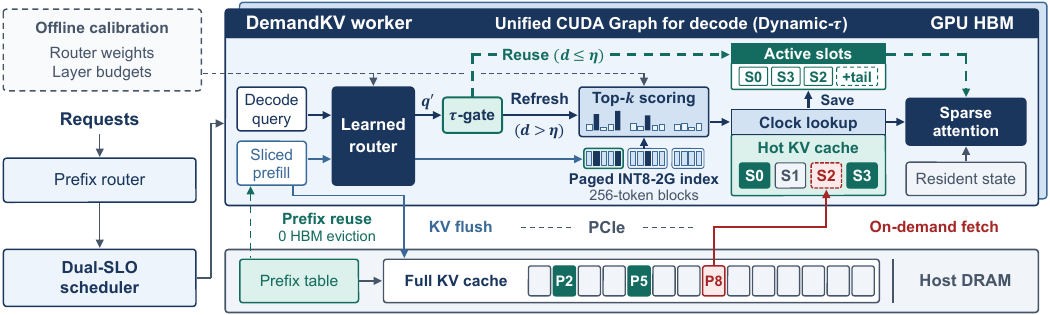}
  \caption{System overview of \sys.}
  \label{fig:overview}
\end{figure}

\Cref{fig:overview} shows the architecture of \sys, which separates lossless full-context KV storage from active attention execution on frozen models.
In the lower host DRAM tier, \sys stores the lossless \texttt{BF16} \emph{Full KV cache} in fine-grained pages alongside a \emph{Prefix table} that tracks cached multi-turn histories.
In the upper GPU HBM tier, each worker drops linear-growth KV residency and keeps only a compact routing index, a fixed-capacity per-layer \emph{Hot KV cache} for recently used pages, and fixed-size per-request \emph{Resident state}.
This \emph{Resident state} holds non-global linear or local-window layer states, permanently pinned sink and recent tokens, and a lightweight running value summary for unselected tokens.
Because host DRAM always holds the master copy of completed KV pages, evicting an old page from the GPU hot cache simply overwrites its slot with zero PCIe writebacks.

Before serving begins, a one-time \emph{Offline calibration} pass on the unmodified checkpoint produces lightweight \emph{Learned router} weights and fixed-sum per-layer page budgets tilted toward sensitive layers.
Online, an arriving multi-turn request is steered by the \emph{Prefix router} to the worker caching its conversation history, where the \emph{Dual-SLO scheduler} runs prefill in layer-wise slices as \emph{Sliced prefill} so long prompts do not stall ongoing decodes.
For new uncached tokens, each global-attention layer runs the \emph{Learned router} to append compact entries to the HBM index while asynchronously streaming full KV pages to host DRAM via \emph{KV flush}, avoiding multi-layer KV accumulation in HBM.
When a prompt hits historical blocks in the \emph{Prefix table}, existing HBM index blocks are shared directly while historical \texttt{BF16} KV pages stay in host DRAM and stream layer by layer through a reusable HBM buffer to compute attention for the new turn.
This in-place \emph{Prefix reuse} avoids recomputation with zero HBM evictions, preventing multi-gigabyte prefix reloads from displacing active requests.

During decode, fixed per-layer page budgets keep active tensor shapes constant so page selection, cache lookup, and miss fetching run inside one static \emph{Unified CUDA Graph} without CPU synchronization.
Even with a compact HBM index, scanning tens of thousands of entries on every decode step is costly and redundant when adjacent steps share most active pages.
\sys therefore places a \emph{$\tau$-gate} before index scoring to decide whether each layer must rescan the index or can reuse its previous page selection.
At each global-attention layer, the \emph{Decode query} passes through the \emph{Learned router} to form a compact query $q'$, and the \emph{$\tau$-gate} compares the query shift $d$ since that layer's last scan against a threshold $\eta$.
When $d > \eta$, execution takes the \emph{Refresh} path to score the HBM index, select the top pages within the layer's budget, and probe the \emph{Hot KV cache}.
Pages already in HBM are read directly, whereas missed host pages enter the hot cache through an asynchronous \emph{On-demand fetch} over PCIe overlapped with hit-page compute, updating the layer's \emph{Active slots}.
When $d \le \eta$, execution takes the \emph{Reuse} shortcut to bypass index scoring and PCIe transfers altogether, running \emph{Sparse attention} directly over the saved \emph{Active slots} and \emph{Resident state}.

Making this demand-paged pipeline lossless across heterogeneous frozen models while skipping redundant index scans requires the learned retrieval mechanisms in \cref{sec:index}.
Sustaining high multi-turn concurrency without CPU stalls, PCIe bottlenecks, or prefill-decode interference requires the tiered memory and scheduling runtime in \cref{sec:runtime}.

\section{Spatial and Temporal Learned KV Retrieval}
\label{sec:index}

Without modifying frozen model weights, \sys must select a small fixed-size KV working set from a compact HBM index without losing Full-KV accuracy or scanning the full index on every decode step.
We achieve this through a position-decoupled \texttt{INT8-2G} router in \cref{sec:index_router}, offline water-filling layer budgets in \cref{sec:index_budget}, zero-PCIe tail value compensation in \cref{sec:index_vmean}, and query-drift-gated scan skipping in \cref{sec:index_dyntau}.

\subsection{Position-Decoupled Router and INT8-2G Index}
\label{sec:index_router}

Compressing keys directly with a low-rank projection fails over long contexts on frozen models because RoPE~\cite{su2024roformer} rotates channels by absolute position and entangles token meaning with position.
Key-only routers also miss tokens with moderate attention scores but large value norms, while native rotary indexers such as DSA~\cite{deepseek2025v32} cannot run on position-free NoPE global layers.
\sys resolves these issues by applying the exact inverse rotation $\mathrm{RoPE}^{-1}$ before compression to form a 64-dimensional index vector and query vector whose inner product predicts token importance.
The first 32 dimensions linearly project the position-free query and the concatenated position-free key and value so both token semantics and value magnitude are encoded.
The remaining 32 dimensions copy 16 rotary frequency planes directly from the post-RoPE key and apply a learned 2D rotation-scaling block to each matching query plane so absolute positions cancel and only relative distance remains, while on NoPE layers all 64 dimensions encode semantics and values.
All router weights are trained once offline on the frozen checkpoint via KL distillation against full-attention distributions over distant tokens on general long-context text, taking 0.85--6.16 single-H200 hours and adding 17--104\,MiB of weights across our three 27B--109B models.
As \cref{fig:train}a shows, this offline calibration lifts the hardest deep layers and reaches 94.2\%--97.9\% mean distant-token recall across all three architectures.

Storing this 64-dimensional index in \texttt{BF16} would still consume 128\,B per KV head and token, so \sys quantizes the index to \texttt{INT8} to halve HBM footprint and scan bandwidth.
However, sharing a single \texttt{INT8} scale across all 64 channels degrades accuracy because rotary position channels exhibit $1.8\times$--$3.6\times$ larger peak magnitudes than semantic channels and inflate semantic quantization error.
\sys therefore adopts two-group \texttt{INT8-2G} quantization with separate \texttt{FP16} scales for the 32 semantic channels and 32 position channels, occupying 68\,B per KV head and token or 6.6\%--13.3\% of \texttt{BF16} KV while cutting semantic quantization error by $3.2\times$--$8.9\times$.
During scoring, query sub-heads within each GQA group~\cite{ainslie2023gqa} normalize their predicted logits across the sequence via log-sum-exp before pooling across sub-heads and taking the maximum over every $P{=}4$ contiguous tokens as the page score.
Pages covering the first 64 sink tokens~\cite{xiao2024streamingllm} and the latest 256 local tokens are permanently retained in the active set.

\subsection{Layer-Wise Water-Filling Page Budgets}
\label{sec:index_budget}

\begin{figure}[t]
  \centering
  \includegraphics[width=0.74\textwidth]{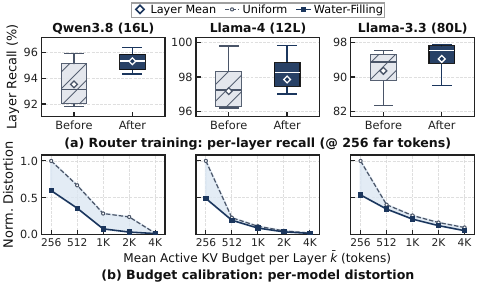}
  \caption{(a) Per-layer distant-token recall before and after router training and (b) normalized attention distortion under uniform versus water-filling layer budgets.}
  \label{fig:train}
\end{figure}

Even with accurate per-layer page rankings, giving every global-attention layer the same budget $\bar{k}$ hurts accuracy because single-layer attention distortion varies by $5.8\times$--$42.5\times$ across layers at $\bar{k}{=}1\mathrm{K}$~\cite{fei2026layerwise,feng2025adakv}.
Across our models, the most sensitive 20\% of global layers account for 48\%--82\% of total sparsification error, so a uniform budget wastes HBM slots on mostly local layers while starving global retrieval layers.
\sys profiles each global layer $\ell \in \mathcal{L}_{\mathrm{full}}$ in isolation on Full-KV forward trajectories over a few calibration sequences to measure its normalized attention-output L1 distortion curve $D_\ell(k)$ across candidate budgets $k$.
Holding the model-wide mean active budget fixed at $\bar{k}$, greedy offline water-filling solves
\begin{equation}
  \min_{\{k_\ell\}}\; \sum_{\ell \in \mathcal{L}_{\mathrm{full}}} D_\ell(k_\ell)
  \quad\text{s.t.}\quad
  \sum_{\ell \in \mathcal{L}_{\mathrm{full}}} k_\ell = |\mathcal{L}_{\mathrm{full}}|\,\bar{k}.
  \label{eq:waterfill}
\end{equation}
As \cref{fig:train}b shows, shifting page quotas toward bottleneck layers cuts total model distortion by 19\%--73\% across the three architectures at the same mean budget $\bar{k}$.
Because each layer's quota $k_\ell$ is fixed offline and remains constant regardless of context length, GPU selection buffers maintain strictly static tensor shapes for single-CUDA-Graph capture in \cref{sec:runtime}.

\subsection{Zero-PCIe Tail Value Compensation}
\label{sec:index_vmean}

At 64K--128K context lengths, tens of thousands of diffuse tokens outside the top-1K budget still hold 5\%--20\% of total attention probability mass.
Simply dropping these unselected tokens inflates the normalized weights of selected peaks and removes the background value mean, compounding hidden-state drift across 80-layer dense models, yet reading cold host pages to recover the tail would saturate PCIe.
\sys restores this background contribution purely from HBM statistics with zero host DRAM reads.
Comparing the selected pages' log-sum-exp score against the full-sequence log-sum-exp computed during \cref{sec:index_router} scoring estimates the uncovered tail probability weight, while a 4\,KiB per-layer HBM running \texttt{FP32} value sum provides the sequence value mean $\bar{v}$ as an accurate proxy for the diffuse tail mean when context length far exceeds $k_\ell$.
Blending the selected-page sparse attention output linearly with $\bar{v}$ weighted by the uncovered tail mass eliminates deep-layer truncation drift without issuing a single PCIe transfer.

\subsection{Query-Drift-Gated Temporal Reuse}
\label{sec:index_dyntau}

Scanning tens of thousands of HBM index entries across 12--80 global layers on every decode step still consumes 20\%--50\% of step latency.
Although adjacent steps share most active pages, skipping index scans on a fixed periodic stride lags behind abrupt attention shifts at code newlines, tool-argument transitions, or multi-hop retrieval jumps and hurts accuracy.
Because router scoring is governed by compact inner products while local tokens remain pinned in HBM, distant page rankings shift significantly only when a layer's semantic query vector $q^{\mathrm{sem}}_{g,t}$ drifts from the anchor $q^{\mathrm{sem}}_{g,t_{\mathrm{ref}}}$ recorded at its last index scan $t_{\mathrm{ref}}$.
Before reading the paged index at layer $\ell$, the $\tau$-gate evaluates the max-head normalized query drift
\begin{equation}
  d_\ell(t) = \frac{1}{\mu_\ell}\max_{g} \frac{\big\|q^{\mathrm{sem}}_{g,t} - q^{\mathrm{sem}}_{g,t_{\mathrm{ref}}}\big\|_2^2}{\big\|q^{\mathrm{sem}}_{g,t}\big\|_2^2 + \big\|q^{\mathrm{sem}}_{g,t_{\mathrm{ref}}}\big\|_2^2 + \epsilon}.
  \label{eq:dynamic_tau}
\end{equation}
Taking the maximum across query heads $g$ ensures that even a single retrieval head pivoting to a new distant target triggers an immediate rescan, while normalizing by the layer's online running mean single-step drift $\mu_\ell$ allows one fixed threshold $\eta$ to transfer across models and layer depths without per-model tuning.

When $d_\ell(t) > \eta$, the $\tau$-gate triggers \emph{Refresh} to update the query anchor and rescan the \texttt{INT8-2G} index for fresh active pages, whereas when $d_\ell(t) \le \eta$ it selects \emph{Reuse} to skip index scoring and cache replacement and attend directly over the saved active pages.
Crucially, this gate skips only the read-only index scan and never the per-step state write, so every step still appends the new token's \texttt{BF16} KV, 68\,B index entry, and running value sum in $O(1)$ time.
Every subsequent \emph{Refresh} therefore observes a gap-free history, and \cref{sec:runtime} details how the runtime executes these data-dependent branches and page fetches inside a single static CUDA Graph.

\section{Tiered Memory and Demand-Paged Serving Runtime}
\label{sec:runtime}

Logical sparse selection in \cref{sec:index} does not by itself deliver online serving throughput because cold PCIe sparse fetches, CPU page-fault handling, and monolithic multi-turn prefills stall GPUs or evict active requests.
This section follows a request's lifecycle through \sys's runtime across a clean-eviction tiered memory hierarchy in \cref{sec:runtime_memory}, single-layer async prefill and in-place prefix reuse in \cref{sec:runtime_prefill}, Unified CUDA-Graphed demand decode in \cref{sec:runtime_decode}, and layer-sliced Dual-SLO scheduling with prefix routing in \cref{sec:runtime_sched}.

\subsection{Clean-Eviction Multi-Tier Memory Hierarchy}
\label{sec:runtime_memory}

Modern heterogeneous LLMs combine fixed-size layer states with linear-growth global KV caches, where pre-allocating rectangular HBM slabs wastes capacity on shorter turns while paging at coarse block sizes inflates PCIe traffic on sparse misses.
\sys keeps fixed-size linear or local-window states~\cite{yang2025gated} and the 4\,KiB per-layer running value sum permanently in GPU HBM, while managing the 68\,B \texttt{INT8-2G} index as a pool of 256-token physical blocks with reference counting and hash-indexed LRU caching.
Full-precision \texttt{BF16} KV resides in NUMA-local pinned host DRAM under a two-level layout that allocates 256-token blocks at the outer level to align one-to-one with HBM index blocks for prefix sharing~\cite{kwon2023pagedattention,qin2025mooncake}, and subdivides each block into 64 contiguous $P{=}4$-token pages at the inner level to avoid PCIe read amplification.
In GPU HBM, each global layer assigns every active batch slot and local KV head an isolated, fixed-capacity Clock hot-page cache sized at $4\times$ the layer's page budget alongside GPU-resident forward and reverse page tables.
Because adjacent decode steps share most active pages in \cref{sec:bg_obs}, this hot cache serves over 90\% of page reads directly from HBM unlike cold sparse-fetch engines~\cite{lee2024infinigen}, and under tensor parallelism all index blocks, Clock caches, and host slabs shard across local KV heads with zero cross-GPU paging traffic.

\begin{figure}[tbp]
  \centering
  \includegraphics[width=0.76\textwidth]{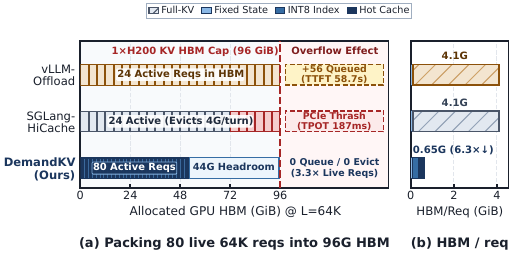}
  \caption{Active GPU HBM footprint and request concurrency on Qwen3.8-27B. (a) Concurrent 64K-context requests accommodated within a single-H200 HBM budget. (b) Per-request active HBM breakdown.}
  \label{fig:hbm_capacity}
\end{figure}

Conventional OS virtual memory and two-way swap caches must track dirty bits and write modified victim pages back across the interconnect upon eviction, consuming reverse PCIe bandwidth and stalling replacements.
\sys eliminates eviction writebacks by ensuring that host DRAM always holds the master copy of every completed 4-token KV page.
During prefill, all completed prompt pages stream once into host DRAM, while during decode each newly generated token writes into its HBM hot-cache slot and triggers an in-graph asynchronous zero-copy CUDA UVA flush to host DRAM as soon as the fourth token completes that page, leaving partially filled tail pages and pinned sink or recent pages protected from replacement.
Every evictable HBM Clock slot is therefore guaranteed to be a clean read-only replica of host DRAM, so eviction simply clears the old mapping and overwrites the slot in place with zero dirty-bit tracking and zero PCIe writebacks.

\Cref{fig:hbm_capacity} shows how this hierarchy expands online concurrency for Qwen3.8-27B at 64K context within a 96\,GiB single-H200 KV budget.
In \cref{fig:hbm_capacity}b, per-request active HBM drops by $6.3\times$ from 4.1\,GiB under Full-KV to 0.65\,GiB across fixed layer state, the paged \texttt{INT8-2G} index, and the $4{\times}k$ Clock hot cache.
In \cref{fig:hbm_capacity}a, full-KV offloading engines fit at most 24 active requests in HBM and force the remaining 56 concurrent sessions into long admission queues that violate TTFT or multi-gigabyte per-turn PCIe thrashing that violates TPOT.
By contrast, \sys accommodates all 80 active requests for $3.3\times$ higher live concurrency backed by 320\,GiB of logical \texttt{BF16} KV in host DRAM while retaining 44\,GiB of HBM headroom.

\subsection{Single-Layer Async Prefill and Zero-Eviction Prefix Reuse}
\label{sec:runtime_prefill}

Materializing multi-layer \texttt{BF16} KV caches in HBM during 64K--128K prefills would immediately overflow the compact per-request footprint established in \cref{sec:runtime_memory}.
Each \sys GPU worker instead allocates a single reusable HBM staging buffer across the entire model, occupying just 64--256\,MiB per GPU across our three models independent of model depth and active concurrency.
Whenever a global-attention layer finishes computing a prompt chunk into this buffer, the main compute stream packs 68\,B \texttt{INT8-2G} entries into HBM index blocks and updates the running value sum, while a background DMA stream scatters the full \texttt{BF16} KV pages into pinned host DRAM via zero-copy UVA using a capped number of thread blocks so it never contends for GPU SMs with subsequent GEMMs.
Before the next global layer reuses the buffer, an in-HBM copy populates the layer's initial Clock hot-cache slots with pinned sink and recent pages, bounding peak prefill KV memory strictly to a single layer.

In multi-turn sessions where roughly half of all prompt blocks match historical context, conventional offloading engines~\cite{cheng2025lmcache,zheng2024sglang,gao2024cachedattention} must copy gigabytes of cached \texttt{BF16} prefix KV from host DRAM back into full HBM before computing attention, evicting other active requests.
\sys indexes its HBM \texttt{INT8-2G} pool and host \texttt{BF16} KV pool under identical 256-token rolling block hashes so resident HBM index blocks share via reference counting in $O(1)$ on a prefix hit, while fixed-size non-global layer states restore directly from host snapshots.
For global-attention layers, cached \texttt{BF16} prefix KV stays in place in host DRAM, and each layer first computes self-attention over the new suffix chunk in HBM before streaming the host prefix tile by tile through the same single-layer staging buffer via UVA to merge cross-attention via online softmax and rebuild any evicted index blocks on the fly.
Immediately reusing the staging buffer at the next global layer yields zero HBM evictions on multi-turn prefix hits, and advancing prefill one layer at a time directly enables layer-boundary preemption in \cref{sec:runtime_sched}.

\subsection{Unified CUDA-Graphed Demand Decode}
\label{sec:runtime_decode}

\begin{figure}[tbp]
  \centering
  \includegraphics[width=0.68\textwidth]{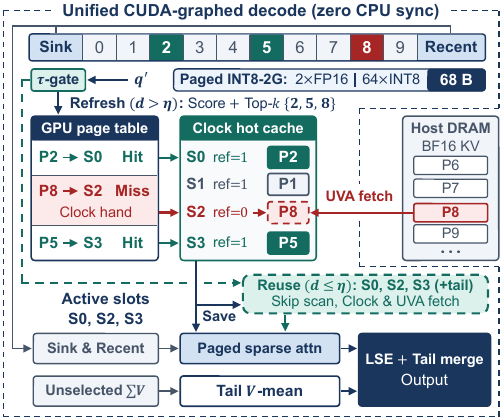}
  \caption{Unified CUDA-Graphed demand-paged decode workflow.}
  \label{fig:decode_mech}
\end{figure}

During autoregressive decode, per-layer execution spans tens of microseconds, so trapping cache misses to CPU threads~\cite{ruan2020aifm} or branching on the host between index rescan and reuse breaks CUDA-Graph capture and introduces severe synchronization stalls.
Under continuous batching, query drift $d_\ell(t)$ in \cref{eq:dynamic_tau} also varies independently across requests and layers, meaning that within the same batched step at layer $\ell$ some request slots require an index \emph{Refresh} while stable slots take the \emph{Reuse} fast path.
Because offline water-filling fixes static per-layer buffer shapes in \cref{sec:index_budget}, \sys captures the entire multi-layer decode step into one static \emph{Unified CUDA Graph} in \cref{fig:decode_mech}, where every active slot first unconditionally appends the new token's KV to its hot-cache slot with asynchronous UVA flush upon completing a 4-token page alongside its 68\,B index entry and running value sum.
An in-graph $\tau$-gate kernel then evaluates \cref{eq:dynamic_tau} to write a per-request GPU branch flag, pushing all dynamic control flow down to GPU thread blocks.

\Cref{fig:decode_mech} traces a request slot taking the \emph{Refresh} path.
The \texttt{INT8-2G} scorer first scans the paged HBM index to select the layer's top-$k$ logical pages, and the \emph{GPU page table} kernel looks up each page within that request and head's isolated translation table.
Resident HBM hits such as \texttt{P2 $\to$ S0} and \texttt{P5 $\to$ S3} emit their hot-cache slot IDs and refresh their access timestamps, whereas an uncached miss such as \texttt{P8} advances the \emph{Clock hand} to claim an unpinned cold clean slot \texttt{S2} in place with zero host writeback.
A CUDA-event fork inside the static graph then overlaps PCIe latency across two GPU streams, with the forked DMA stream pulling the under-10\% missed pages from pinned host DRAM via 64-bit zero-copy \emph{UVA fetch} while the main compute stream concurrently runs \emph{Paged sparse attn} over the over-90\% HBM hits and pinned sink or recent pages.
Once the UVA loads join back onto the compute stream, a short second pass attends over the newly fetched slots, merges hit and miss outputs via online softmax, blends the \emph{Tail $V$-mean} compensator, and records the resulting \emph{Active slots} for subsequent steps.

For any request slot taking the \emph{Reuse} fast path, the static CUDA Graph launches the exact same kernel topology without host branching, but thread blocks assigned to that slot in index scoring, top-$k$ selection, Clock replacement, and forked DMA fetching check the GPU branch flag at entry and exit immediately with zero index scans and zero PCIe reads.
A lightweight GPU kernel loads the previously saved \emph{Active slots}, appends any newly opened \texttt{+tail} hot-cache slot when generation crosses a 4-token page boundary, and runs single-pass pure-HBM sparse attention with tail value compensation.
Because Clock caches and page tables are physically isolated per batch slot and KV head, misses in concurrent requests can never evict another slot's saved active pages across multi-step reuse streaks.

\subsection{Layer-Sliced Dual-SLO Scheduler and Prefix Router}
\label{sec:runtime_sched}

Under online multi-turn traffic, interleaving full-model token chunks of incoming prefills between decode steps~\cite{agrawal2024sarathiserve,kwon2023pagedattention} faces a sharp chunk-size dilemma on deep models with host-resident prefixes~\cite{zhong2024distserve}.
Running a 4K-token chunk through all 80 layers of Llama-3.3-70B stalls concurrent decodes for hundreds of milliseconds past TPOT targets, yet shrinking chunks to a few hundred tokens lowers GEMM utilization and forces \cref{sec:runtime_prefill}'s prefix path to re-stream a 60K host prefix dozens of times.
Because \sys pipelines prefill one layer at a time through a single staging buffer, its scheduler keeps compute-efficient 4K-token chunks that stream any cached host prefix at most once and instead preempts prefill at layer boundaries.
On each scheduling tick, the controller estimates remaining TPOT slack by subtracting the running average decode step latency from the target TPOT and executes only as many prefill layers as fit within that slack, deferring prefill whenever slack vanishes.
Pausing at a layer boundary retains just one intermediate hidden-state activation tensor in HBM before running a batched decode step, paired at admission with shortest-uncached-suffix prioritization to prevent head-of-line blocking under bursty arrivals.

Across multi-GPU data-parallel replicas, cache-oblivious routing scatters follow-up turns onto cold replicas and wastes cached host prefixes, whereas naive longest-prefix routing funnels every user sharing a short system prompt onto a single GPU hotspot.
\sys runs a lightweight CPU router with no GPU context that computes identical 256-token rolling block hashes to maintain shadow LRUs of each replica's cached host KV blocks~\cite{zheng2024sglang,qin2025mooncake} and selects the replica minimizing predicted queue-plus-prefill time and active decode load.
A 2K-token prefix-affinity threshold activates cross-replica cache-miss penalties only when the warmest replica matches at least 2,048 prefix tokens, balancing new sessions evenly across GPUs while pinning long multi-turn coding and agent sessions to their warm replica's zero-eviction host cache.

\section{Implementation}
\label{sec:impl}

We implement \sys in roughly 28,800 lines of Python and 7,300 lines of custom Triton~\cite{tillet2019triton} GPU kernels atop PyTorch~\cite{paszke2019pytorch} and NCCL.
To ensure fair execution parity with online serving baselines in \cref{sec:eval_setup}, the model backbone directly reuses Hopper \texttt{FP8} CUTLASS GEMMs, fused MoE kernels, and FlashAttention-3~\cite{shah2024flashattention3} from vLLM~\cite{kwon2023pagedattention} alongside \texttt{fla} chunked kernels for linear Gated DeltaNet~\cite{yang2025gated} layers, loading unmodified HuggingFace checkpoints without weight conversion.

All retrieval and demand-paging primitives execute as fused Triton kernels without host synchronization.
Because downstream Clock lookup and paged sparse attention are invariant to selected page order, \sys avoids costly global sorting across tens of thousands of candidate pages and instead maps scores to order-preserving integer keys to extract unsorted top-$k$ page IDs via register-level threshold bisection in a few microseconds.
For models with native multi-token prediction heads~\cite{gloeckle2024mtp} such as Qwen3.8-27B, \sys keeps the single-layer draft head inside a small HBM sliding-window KV buffer with zero PCIe reads.
During two-token target verification, both consecutive queries scan the \texttt{INT8-2G} index jointly in one pass to extract their deduplicated active-page union for a single Clock lookup and overlapped UVA fetch, rolling back rejected draft tokens in $O(1)$ by decrementing logical length pointers and subtracting the rejected value vector from the running sum without copying KV data.

On multi-GPU servers, each worker binds disjoint CPU cores and NUMA-local pinned host KV slabs to its GPU's PCIe root complex at startup to prevent cross-socket interconnect traffic.
Workers pre-capture static Unified CUDA Graphs across padded batch-size and sequence-length buckets while sharing a single CUDA Graph memory pool handle across all buckets, bounding graph-private workspace HBM to the single largest bucket rather than multiplying workspace memory across buckets.
When active requests finish out of order at runtime, $O(1)$ GPU lane compaction updates a logical-to-physical slot indirection table so physical Clock hot caches and layer states stay stationary in HBM without graph recapture.

\section{Evaluation}
\label{sec:eval}

We evaluate \sys across long-context generation quality, online multi-turn serving performance, decode and prefill phase breakdowns, and co-design ablations.

\subsection{Experimental Setup}
\label{sec:eval_setup}

All experiments run on four 141\,GiB NVIDIA H200 SXM GPUs interconnected via NVLink and paired with 560\,GiB of NUMA-local pinned DDR5 host DRAM over PCIe Gen5 $\times 16$.
We evaluate the three unmodified \texttt{FP8} models in \cref{tab:eval_setup}, running online serving across all engines with identical parallelism at \texttt{DP=4} with native 1-step MTP~\cite{gloeckle2024mtp} on Qwen3.8-27B, \texttt{TP=4, EP=4} on Llama-4-Scout, and \texttt{TP=2, DP=2} on Llama-3.3-70B.

For generation quality at $\bar{k}{=}1\mathrm{K}$ active global-attention tokens, we compare against eviction policies ExpectedAttn~\cite{devoto2025expected} and Ada-SnapKV~\cite{li2024snapkv,feng2025adakv}, training-free selectors Quest~\cite{tang2024quest} and ShadowKV~\cite{sun2024shadowkv}, and frozen-backbone distilled indexers SeerAttn-R~\cite{gao2025seerattentionr} and DSA~\cite{deepseek2025v32}.
For online serving, we compare against HBM-resident vLLM~\cite{kwon2023pagedattention} and SGLang~\cite{zheng2024sglang} with prefix caching and FlashAttention-3~\cite{shah2024flashattention3}, KV-quantized vLLM-FP8KV and SGLang-FP8KV, and host-offloading vLLM-Offload~\cite{cheng2025lmcache} and SGLang-HiCache backed by the same 560\,GiB host pool.

\begin{table}[t]
  \centering
  \footnotesize
  \definecolor{setuphdr}{HTML}{EEF3F9}
  \caption{Evaluated models and long-context benchmarks.}
  \label{tab:eval_setup}
  \begingroup
  \setlength{\tabcolsep}{11pt}
  \setlength{\aboverulesep}{0pt}
  \setlength{\belowrulesep}{0pt}
  \renewcommand{\arraystretch}{1.04}
  \begin{tabular}{llcr}
    \toprule
    \rowcolor{setuphdr}\rule{0pt}{2.05ex}\textbf{Model} & \textbf{Arch.} & \textbf{Attn.\ Layers} & \textbf{KV / Tok} \\[0.18ex]
    \midrule
    \rule{0pt}{1.95ex}Qwen3.8-27B & Hybrid & 16 / 64 & 64\,KB \\
    Llama-4-Scout (109B) & MoE & 12 / 48 & 48\,KB \\
    Llama-3.3-70B & Full-Attn & 80 / 80 & 320\,KB \\[0.16ex]
    \bottomrule
    \noalign{\vskip 3pt}
    \toprule
    \rowcolor{setuphdr}\rule{0pt}{2.05ex}\textbf{Benchmark} & \textbf{Domain} & \textbf{Max Len} & \textbf{Samples} \\[0.18ex]
    \midrule
    \rule{0pt}{1.95ex}AA-LCR & Doc QA & 122K & 100 \\
    BFCL-LC & Tool Use & 79K & 200 \\
    SWE-500 & Coding & 227K & 500 \\
    MRCR & Multi-turn & 69K & 600 \\
    RULER & Retrieval & 128K & 1{,}320 \\[0.16ex]
    \bottomrule
  \end{tabular}
  \endgroup
\end{table}

We evaluate quality on the five benchmarks in \cref{tab:eval_setup}~\cite{patil2024bfcl,jimenez2024swebench,hsieh2024ruler} totaling 8{,}160 samples across the three models, and replay Mooncake's \texttt{Conv-Prefix} and \texttt{Agent-Multiturn} production traces~\cite{qin2025mooncake} for online serving.
Following prior serving studies~\cite{zhong2024distserve,agrawal2024sarathiserve}, Dual-SLO bounds for Qwen3.8-27B, Llama-4-Scout, and Llama-3.3-70B are 100, 125, and 150\,ms for mean decode TPOT, paired with 15, 18.8, and 22.5\,s TTFT on \texttt{Conv-Prefix} and 25, 31.3, and 37.5\,s on \texttt{Agent-Multiturn}.

\begin{table}[tbp]
  \centering
  \definecolor{rowfullkv}{HTML}{F1F3F6}
\definecolor{rowdsa}{HTML}{FDF1F1}
\definecolor{rowours}{HTML}{E7F0FA}
\caption{Accuracy across models and long-context benchmarks. Dashes denote methods inapplicable to NoPE layers.}
\label{tab:quality_baselines}
\begingroup
\scriptsize
\setlength{\tabcolsep}{4.3pt}
\setlength{\aboverulesep}{0pt}
\setlength{\belowrulesep}{0pt}
\renewcommand{\arraystretch}{1.08}
\begin{tabular}{@{}lc ccccc p{3pt} ccccc p{3pt} ccccc@{}}
    \toprule
    \rule{0pt}{2.1ex} & & \multicolumn{5}{c}{\textbf{Qwen3.8-27B} (Hybrid GDN)} & & \multicolumn{5}{c}{\textbf{Llama-4-Scout} (iRoPE MoE)} & & \multicolumn{5}{c}{\textbf{Llama-3.3-70B} (Dense GQA)} \\
    \cmidrule(lr){3-7}\cmidrule(lr){9-13}\cmidrule(lr){15-19}
    \rule{0pt}{2.0ex}\textbf{Method} & $\bar{k}$ & \textbf{RUL} & \textbf{LCR} & \textbf{SWE} & \textbf{BFC} & \textbf{MRC} & & \textbf{RUL} & \textbf{LCR} & \textbf{SWE} & \textbf{BFC} & \textbf{MRC} & & \textbf{RUL} & \textbf{LCR} & \textbf{SWE} & \textbf{BFC} & \textbf{MRC} \\[0.2ex]
    \midrule
    \rowcolor{rowfullkv} Full-KV & All & 92.1 & 69.0 & 34.2 & 54.0 & 84.3 & & 74.3 & 25.0 & 8.4 & 8.0 & 31.6 & & 83.2 & 10.0 & 5.8 & 14.0 & 30.0 \\
    \midrule
    ExpectedAttn & 1K & 20.2 & 7.0 & 1.0 & 3.0 & 0.0 & & 26.5 & 7.0 & 0.2 & 0.5 & 2.4 & & 29.6 & 0.0 & 0.0 & 4.5 & 0.1 \\
    Ada-SnapKV & 1K & 89.9 & 37.0 & 4.6 & 3.0 & 11.4 & & 71.2 & 19.0 & 1.8 & 2.5 & 9.3 & & 79.8 & 8.0 & 2.0 & 3.5 & 8.8 \\
    Quest & 1K & 88.4 & 24.0 & 7.0 & 33.5 & 60.1 & & 72.9 & 22.0 & 5.8 & \textbf{7.5} & 24.2 & & 80.8 & 11.0 & 3.4 & 5.5 & 17.5 \\
    ShadowKV & 1K & 89.8 & 57.0 & 21.2 & 38.5 & 36.6 & & 71.6 & 24.0 & 7.8 & 6.0 & 22.9 & & 80.4 & 12.0 & 3.6 & 8.5 & 18.9 \\
    SeerAttn-R & 1K & 82.2 & 58.0 & 20.6 & 46.5 & 55.1 & & 51.5 & 17.0 & 4.6 & 5.0 & 20.2 & & 54.1 & 2.0 & 1.8 & 2.0 & 11.0 \\
    \midrule
    \rowcolor{rowdsa}  & 1K & 73.1 & 27.0 & 8.0 & 52.5 & 32.7 & & -- & -- & -- & -- & -- & & 36.3 & 0.0 & 0.0 & 7.0 & 4.2 \\
    \rowcolor{rowdsa} \multirow{-2}{*}{DSA} & 2K & 79.3 & 33.0 & 15.2 & 50.5 & 49.3 & & -- & -- & -- & -- & -- & & 47.3 & 3.0 & 1.0 & 7.5 & 6.1 \\
    \midrule
    \rowcolor{rowours}  & \textbf{1K} & \textbf{92.3} & \textbf{66.0} & \textbf{34.2} & \textbf{53.0} & \textbf{84.2} & & \textbf{74.0} & \textbf{27.0} & \textbf{8.0} & 5.0 & \textbf{30.8} & & \textbf{83.9} & \textbf{16.0} & \textbf{5.4} & \textbf{13.5} & \textbf{26.7} \\
    \rowcolor{rowours}  & 2K & 92.4 & 68.0 & 36.2 & 53.5 & 83.7 & & 74.2 & 26.0 & 7.8 & 5.5 & 31.3 & & 83.6 & 13.0 & 5.8 & 14.5 & 28.6 \\
    \rowcolor{rowours} \multirow{-3}{*}{\textbf{DemandKV}} & 4K & 92.5 & 69.0 & 35.2 & 51.5 & 84.2 & & 74.1 & 28.0 & 7.6 & 4.5 & 31.1 & & 83.5 & 12.0 & 6.6 & 12.5 & 29.0 \\
    \bottomrule
  \end{tabular}
\endgroup

\end{table}

\subsection{Generation Quality and Dynamic-\texorpdfstring{$\tau$}{τ} Fidelity}
\label{sec:eval_quality}

At $\bar{k}{=}1\mathrm{K}$, \sys achieves the highest sparse accuracy on 14 of the 15 model-benchmark columns in \cref{tab:quality_baselines} and matches Full-KV within 0.8 macro points across all three model families.
On container-verified \texttt{SWE-500} bug resolution, Qwen3.8-27B with \sys resolves 34.2\% of issues to match Full-KV exactly, whereas all competing sparse baselines reach only 1.0\%--21.2\%.
Permanent eviction methods remain competitive on single-turn \texttt{RULER} but collapse on multi-turn \texttt{MRCR} and \texttt{SWE-500} because discarded tokens cannot be revived in later turns.
Meanwhile, training-free selectors Quest and ShadowKV lose accuracy on long-document and multi-turn tasks without position decoupling, value norms, and tail compensation, while frozen-backbone DSA drops to 0.0\% on 80-layer Llama-3.3-70B \texttt{AA-LCR} and \texttt{SWE-500} and cannot run on Llama-4-Scout's NoPE global layers.

\begin{figure}[tbp]
  \centering
  \includegraphics[width=0.72\textwidth]{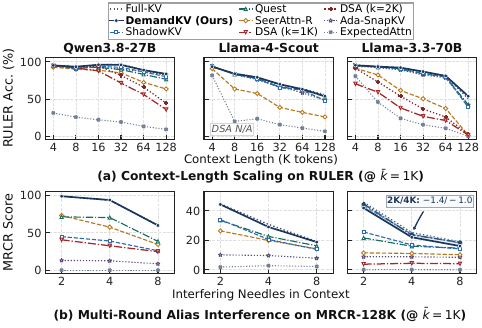}
  \caption{(a) RULER accuracy across context lengths and (b) MRCR-128K score under increasing interfering needles.}
  \label{fig:quality_baselines}
\end{figure}

In \cref{fig:quality_baselines}a, scaling \texttt{RULER} from 4K to 128K at fixed $\bar{k}{=}1\mathrm{K}$ drives ExpectedAttn, SeerAttn-R, and DSA near zero on deep models while Quest and ShadowKV degrade past 64K, whereas \sys tracks Full-KV across the entire span on all three backbones.
In \cref{fig:quality_baselines}b on \texttt{MRCR-128K}, increasing near-identical interfering needles from 2 to 8 across dialogue turns opens a wide deficit for every baseline already at 2 needles.
By contrast, \sys overlaps Full-KV across 2, 4, and 8 needles on Qwen3.8-27B and Llama-4-Scout and closely tracks Full-KV on 80-layer Llama-3.3-70B.

\begin{figure}[tbp]
  \centering
  \begin{minipage}{0.86\textwidth}
  \centering
  \footnotesize
  \definecolor{dyntaubase}{HTML}{F4F6F9}
  \definecolor{dyntauours}{HTML}{EEF5FC}
  \definecolor{dyntaudef}{HTML}{DCEBFA}
  \captionof{table}{Accuracy and scan-skipping efficiency of \mbox{Fixed-$\tau$} versus \mbox{Dynamic-$\tau$} across models and benchmarks.}
  \label{tab:dynamic_tau}
  \begingroup
  \setlength{\tabcolsep}{6.5pt}
  \setlength{\aboverulesep}{0pt}
  \setlength{\belowrulesep}{0pt}
  \renewcommand{\arraystretch}{1.08}
  \begin{tabular}{l >{\columncolor{dyntaubase}}r rr >{\columncolor{dyntauours}}r >{\columncolor{dyntaudef}}r >{\columncolor{dyntauours}}r}
    \toprule
    \rule{0pt}{1.95ex} & \multicolumn{1}{c}{\textbf{Base}} & \multicolumn{2}{c}{\textbf{Fixed-$\tau$}} & \multicolumn{3}{c}{\textbf{Dynamic-$\tau$}} \\
    \cmidrule(lr){2-2}\cmidrule(lr){3-4}\cmidrule(lr){5-7}
    \rule{0pt}{1.90ex}\textbf{Metric} & \multicolumn{1}{r}{$\tau{=}1$} & $\tau{=}2$ & $\tau{=}4$ & \multicolumn{1}{r}{$\eta{=}1.00$} & \multicolumn{1}{>{\columncolor{dyntaudef}}r}{$\eta{=}1.25^*$} & \multicolumn{1}{r}{$\eta{=}1.55$} \\[0.14ex]
    \midrule
    \rule{0pt}{1.95ex}Avg.\ Accuracy (\%) $\uparrow$ & 56.9 & 56.4 & 54.0 & 57.3 & \textbf{57.0} & 56.8 \\[0.12ex]
    \midrule
    \rule{0pt}{1.95ex}Skipped Index Scans (\%) $\uparrow$ & 0.0\% & 50.0\% & 75.0\% & 20.8\% & \textbf{33.2\%} & 47.2\% \\
    Effective Stride ($\bar{\tau}$) $\uparrow$ & 1.00$\times$ & 2.00$\times$ & 4.00$\times$ & 1.26$\times$ & \textbf{1.50$\times$} & 1.89$\times$ \\
    Hot-Cache Miss Rate (\%) $\downarrow$ & 2.83\% & 2.12\% & 1.58\% & 2.68\% & \textbf{2.51\%} & 2.17\% \\[0.12ex]
    \bottomrule
  \end{tabular}
  \endgroup
\end{minipage}

  \par\vspace{6pt}\par
  \includegraphics[width=0.78\textwidth]{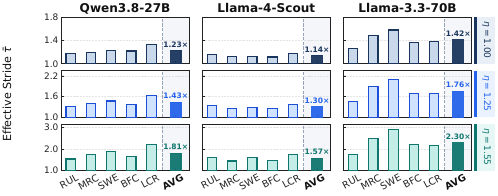}
  \caption{Effective reuse stride of \mbox{Dynamic-$\tau$} across models, tasks, and drift thresholds.}
  \label{fig:dynamic_tau}
\end{figure}

Across all 8{,}160 samples in \cref{tab:dynamic_tau}, skipping scans on a fixed stride at $\tau{=}4$ drops sample-weighted accuracy from 56.9\% at $\tau{=}1$ to 54.0\% due to lag at abrupt attention shifts, whereas \mbox{Dynamic-$\tau$} at the default $\eta{=}1.25$ achieves 57.0\% while skipping 33.2\% of index scans and lowering hot-cache miss rates from 2.83\% to 2.51\%.
Relaxing $\eta$ to 1.55 skips 47.2\% of scans at 56.8\% accuracy, and \cref{fig:dynamic_tau} shows that a single fixed $\eta{=}1.25$ automatically stretches effective reuse stride beyond $2\times$ during structured code continuation on 70B \texttt{SWE-500} while refreshing tightly on retrieval-dense \texttt{RULER}.
With lossless quality certified for this default online configuration, we next benchmark end-to-end online serving against full-accuracy production engines.

\subsection{End-to-End Online Serving Performance}
\label{sec:eval_serving}
\label{sec:eval_offload}

\begin{figure}[tbp]
  \centering
  \includegraphics[width=0.74\textwidth]{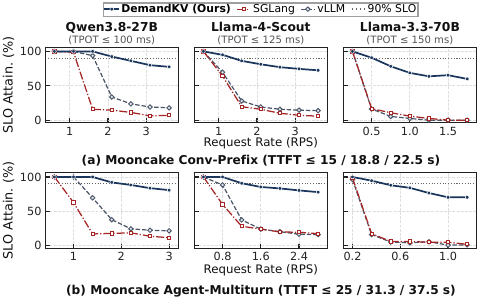}
  \caption{End-to-end online serving Dual-SLO attainment on Mooncake (a) \texttt{Conv-Prefix} and (b) \texttt{Agent-Multiturn} traces.}
  \label{fig:serving_e2e}
\end{figure}

Across both Mooncake traces and all three models in \cref{fig:serving_e2e}, \sys achieves 100\% Dual-SLO attainment alongside vLLM and SGLang at low arrival rates, confirming that paged \texttt{INT8-2G} indexing and Unified CUDA-Graph execution incur zero low-load penalty.
As arrival rates rise, linear HBM KV growth drives vLLM and SGLang over a steep capacity cliff, plunging attainment below 25\% on Qwen3.8-27B and Llama-4-Scout and near zero on 320\,KB/token Llama-3.3-70B.
By retaining full KV histories in host DRAM and bounding active GPU state to a fixed working set, \sys widens the compliant operating range across all six panels and sustains $1.7\times$--$2.8\times$ higher request rates at 90\% Dual-SLO attainment on long-context \texttt{Agent-Multiturn}.

\begin{figure}[tbp]
  \centering
  \includegraphics[width=0.74\textwidth]{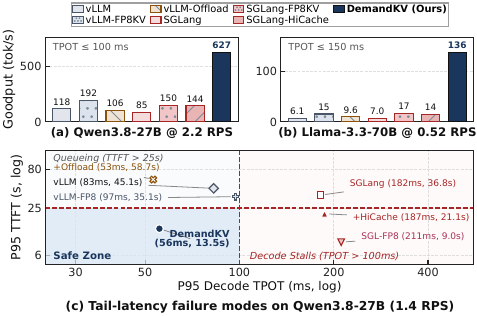}
  \caption{Comparison with KV-quantized and host-offloading engines on Mooncake \texttt{Agent-Multiturn}. (a, b) SLO-compliant goodput. (c) P95 TTFT versus decode TPOT.}
  \label{fig:serving_offload}
\end{figure}

\Cref{fig:serving_offload}a,b tests whether $2\times$ HBM KV quantization or 560\,GiB host-DRAM offloading can prevent collapse near \sys's 90\% Dual-SLO knee on our smallest- and largest-KV models under \texttt{Agent-Multiturn}.
On Qwen3.8-27B at 2.2\,RPS in \cref{fig:serving_offload}a, \sys delivers 627\,tok/s of SLO goodput, outperforming the best quantized baseline vLLM-FP8KV at 192\,tok/s by $3.3\times$ and host-offloading engines by $4.4\times$--$5.9\times$.
On 80-layer Llama-3.3-70B at 0.52\,RPS in \cref{fig:serving_offload}b, where $5\times$ larger KV pages amplify both HBM pressure and PCIe traffic, all six baselines stall at 6.1--17\,tok/s while \sys sustains 136\,tok/s, achieving $8.2\times$ higher SLO goodput than the best quantized baseline and $9.7\times$--$14.2\times$ higher than full-KV host offloading.


\Cref{fig:serving_offload}c diagnoses these failures by plotting P95 decode TPOT against P95 TTFT on Qwen3.8-27B at 1.4\,RPS relative to the 100\,ms TPOT and 25\,s TTFT targets.
Admission-guarded engines vLLM, vLLM-FP8, and vLLM-Offload fall into the upper-left \emph{Queueing} quadrant, keeping decode TPOT under 100\,ms only by stalling incoming turns in admission and host-reload queues for 35.1--58.7\,s.
Conversely, SGLang-HiCache and SGLang-FP8 admit turns aggressively and swap prefixes back into saturated HBM, falling into the right-hand \emph{Decode Stalls} region as HBM evictions and PCIe thrashing push P95 TPOT to 187--211\,ms while HBM-only SGLang violates both targets.
Because \sys streams cached prefixes in place without HBM reload evictions and pages only sparse misses into fixed-capacity hot caches, it is the sole engine inside the lower-left \emph{Safe Zone} at 56\,ms TPOT and 13.5\,s TTFT.

\subsection{Decode and Prefill Phase Breakdown}
\label{sec:eval_breakdown}

\begin{figure}[tbp]
  \centering
  \includegraphics[width=0.78\textwidth]{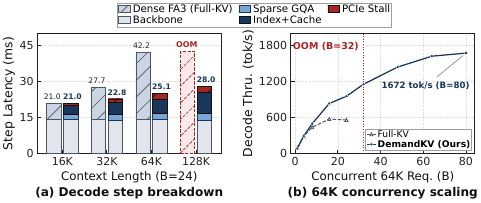}
  \caption{(a) Decode latency breakdown and (b) concurrency scaling on Qwen3.8-27B.}
  \label{fig:decode_scaling}
\end{figure}
\begin{figure}[tbp]
  \centering
  \includegraphics[width=0.78\textwidth]{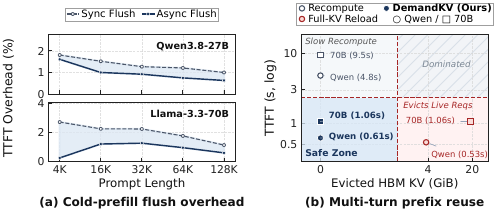}
  \caption{(a) Cold-prefill host-flush TTFT overhead and (b) multi-turn prefix reuse latency versus HBM eviction.}
  \label{fig:prefill_breakdown}
\end{figure}

In \cref{fig:decode_scaling}a on Qwen3.8-27B at $B{=}24$, scaling context from 16K to 128K drives HBM-resident Full-KV step latency sharply upward until running out of memory at 128K, whereas \sys keeps sparse attention constant and masks unhidden PCIe stalls within 1--2.5\,ms to run up to $1.68\times$ faster at 64K and sustain 28.0\,ms at 128K.
When scaling concurrent 64K requests on one H200 in \cref{fig:decode_scaling}b, Full-KV plateaus below 600\,tok/s and runs out of memory at $B{=}32$, while \sys's $6.3\times$ smaller per-request HBM footprint scales concurrency to $B{=}80$ and reaches 1{,}672\,tok/s for nearly $3\times$ higher peak decode throughput.

During cold prefill across 4K--128K prompts in \cref{fig:prefill_breakdown}a, scattering \texttt{BF16} KV pages via an SM-capped background UVA stream overlaps host writes with subsequent layer compute and bounds net TTFT overhead within 1.6\% on Qwen3.8-27B and 1.3\% on Llama-3.3-70B.
On a follow-up turn hitting a 60K cached prefix with 4K new tokens under saturated HBM in \cref{fig:prefill_breakdown}b, recomputing history avoids HBM evictions at the cost of 4.8\,s and 9.5\,s TTFT, whereas bulk Full-KV reload lowers TTFT to 0.53\,s and 1.06\,s but forcibly evicts roughly 4\,GiB and 19\,GiB of active requests' HBM state.
By sharing resident HBM index blocks in $O(1)$ and streaming the 60K host prefix layer by layer through the single-layer staging buffer, \sys accelerates TTFT by $7.9\times$ and $9.0\times$ over recomputation on Qwen3.8-27B and Llama-3.3-70B, matching bulk-reload speed with 0\,GiB of HBM eviction.

\subsection{Co-Design Ablation and Sensitivity}
\label{sec:eval_ablation}

\begin{figure}[tbp]
  \centering
  \includegraphics[width=0.76\textwidth]{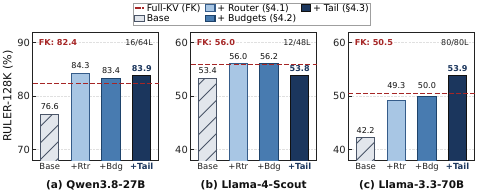}
  \caption{Cumulative ablation of spatial retrieval components on RULER-128K.}
  \label{fig:quality_ablation}
\end{figure}

To test whether all three spatial mechanisms in \cref{sec:index} are necessary across different model architectures, \cref{fig:quality_ablation} cumulatively enables the position-decoupled router \texttt{+Rtr}, water-filled layer budgets \texttt{+Bdg}, and tail value compensation \texttt{+Tail} over Quest as \texttt{Base} on \texttt{RULER-128K}.
On hybrid Qwen3.8-27B and local-global Llama-4-Scout with only 12--16 global layers, HBM-resident recurrent or local-window states already capture local context, so \texttt{+Rtr} alone lifts distant recall enough to match Full-KV.
On 80-layer full-attention Llama-3.3-70B, however, \texttt{+Rtr} rises from 42.2\% to 49.3\% yet still falls short of 50.5\% Full-KV due to inter-layer starvation and deep truncation drift, requiring \texttt{+Bdg} and \texttt{+Tail} to reach 53.9\%.
Together, these three mechanisms safeguard quality across both shallow-global and deep dense backbones, lifting three-model mean accuracy from 57.4\% to 63.9\% above 63.0\% Full-KV.

\begin{figure}[tbp]
  \centering
  \includegraphics[width=0.76\textwidth]{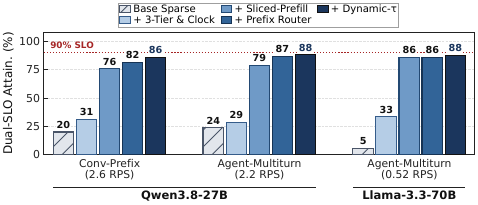}
  \caption{Cumulative ablation of runtime mechanisms on Mooncake traces.}
  \label{fig:ablation_breakdown}
\end{figure}

We next ask whether an accurate sparse selector can achieve high online throughput simply by fetching selected pages from host DRAM without \cref{sec:runtime}'s runtime co-design.
Starting from our full spatial retrieval pipeline above as \texttt{Base Sparse} under standard chunked prefill and round-robin dispatch in \cref{fig:ablation_breakdown}, cold per-step host fetches attain only 5\%--24\% Dual-SLO across Mooncake workloads.
Adding the clean-eviction tiered memory pool, in-place prefix streaming, and graphed Clock hot cache absorbs step-to-step locality to lift 70B attainment by $6.6\times$ to 33\%, while layer-sliced prefill removes decode stalls for the largest single jump of 45--53 percentage points to reach 76\%--86\%.
Enabling the host-cache-aware prefix router and in-graph \mbox{Dynamic-$\tau$} then eliminates cross-replica cold misses and redundant index scans to reach 86\%--88\% Dual-SLO attainment.

\begin{figure}[tbp]
  \centering
  \includegraphics[width=0.76\textwidth]{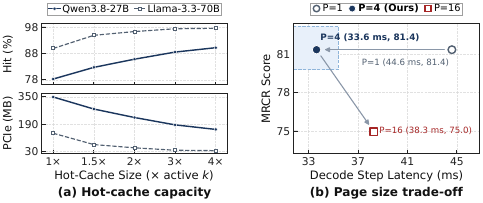}
  \caption{Sensitivity to (a) HBM hot-cache capacity and (b) KV page size.}
  \label{fig:hyperparam_sensitivity}
\end{figure}

Finally, we evaluate whether \sys relies on fragile tuning of its two core memory parameters, HBM hot-cache capacity and KV page granularity $P$.
Sweeping hot-cache capacity from $1\times$ to $4\times$ the active budget $k$ at 64K context in \cref{fig:hyperparam_sensitivity}a raises hit rates from 78\% to 90\% on Qwen3.8-27B and from 90\% to 98\% on Llama-3.3-70B, with both curves plateauing smoothly around $3{\times}k$ while cutting per-step PCIe traffic by $2\times$--$4\times$.
Varying page size $P \in \{1, 4, 16\}$ on 64K \texttt{MRCR} in \cref{fig:hyperparam_sensitivity}b shows that $P{=}1$ slows step latency to 44.6\,ms from fine-grained page-table and uncoalesced UVA overhead, whereas $P{=}16$ wastes the fixed 1K quota on irrelevant neighbors within each page and drops accuracy by 6.4 points to 75.0, making $P{=}4$ at 33.6\,ms and 81.4 accuracy a clear sweet spot.

Taken together, our experiments show that partial solutions fail along at least one axis of the multi-turn serving trilemma.
Heuristic eviction and existing sparse indexers lose multi-turn or deep-model accuracy, KV quantization and full-KV offloading collapse under admission queueing or prefix-reload thrashing, and even lossless sparse selection stalls below 25\% Dual-SLO when layered naively over host DRAM.
Co-designing frozen-backbone learned retrieval with clean-eviction hot caching, single-graph demand decode, and zero-eviction layer-sliced prefill resolves all three bottlenecks simultaneously under one robust default configuration.

\section{Discussion}
\label{sec:discussion}

\para{Scope of fixed-budget sparse retrieval}
For first-turn cold requests with no matching prefix, \sys still computes exact dense prefill and streams full KV asynchronously into host DRAM, so prefill speedups come from multi-turn prefix reuse rather than lossy prompt approximation.
During decode, any fixed-budget top-$k$ mechanism faces an information ceiling when a query requires distinct exact contributions from every historical token simultaneously, such as uniform word-frequency counting across 128K tokens.
Even dense full attention suffers from softmax dilution on uniform global counting, whereas coding, document QA, and tool-use workloads attend primarily to salient spans and background context.
Unlike permanent eviction or native sparse backbones, keeping lossless \texttt{BF16} full KV in host DRAM lets \sys adapt its coverage per request.
Requests needing broader aggregation can raise $\bar{k}$ dynamically as in \cref{tab:quality_baselines} or fall back to \cref{sec:runtime_prefill}'s single-layer host-streaming Full-KV path without recomputing history or evicting active requests.

\para{Host memory scaling and calibration lifecycle}
Offline router calibration runs once per frozen checkpoint and transfers across downstream tasks, though fine-tuning or continued pre-training that alters backbone representations requires re-running a few single-GPU hours of offline distillation.
At runtime, hosting hundreds of long-lived multi-turn sessions can eventually saturate a server's fixed pinned host DRAM pool.
Because 256-token host KV blocks are immutable clean copies, cold session blocks can spill asynchronously via LRU to local NVMe SSDs across user think times without stalling active GPU decode graphs.
Moreover, because the \texttt{INT8-2G} HBM index is decoupled from KV value storage, storing host and hot-cache KV pages in \texttt{FP8} or \texttt{INT8} doubles host capacity and halves PCIe miss traffic without retraining router weights.
Decoupling a compact resident index from tiered data pages lets \sys scale across host DRAM, local flash, and disaggregated memory pools.

\section{Related Work}
\label{sec:related}

\para{Sparse attention and learned indexers}
Token eviction policies~\cite{xiao2024streamingllm,zhang2023h2o,li2024snapkv,feng2025adakv,devoto2025expected,fei2026layerwise} permanently discard unselected KV states after early turns, losing distant context that later dialogue turns revisit.
Training-free selectors such as Quest~\cite{tang2024quest}, DoubleSparse~\cite{yang2024doublesparse}, and MagicPIG~\cite{chen2024magicpig} retain full KV and filter tokens per query via page bounds, outlier channels, or LSH sampling, yet RoPE phase entanglement and uncompensated tail mass hurt their accuracy under tight index budgets.
Among trainable indexers, NSA~\cite{yuan2025nsa} requires pre-training the backbone from scratch, DSA~\cite{deepseek2025v32} adds a heavy shared-mask indexer that fails on NoPE layers, and SeerAttention-R~\cite{gao2025seerattentionr} distills coarse block gates without tail compensation.
\sys instead calibrates lightweight position-decoupled routers directly on frozen full-attention dense, hybrid, and MoE models, pairing sensitivity-guided layer budgets with running tail value compensation to match Full-KV quality.

\para{Dense hierarchical context caching}
Hierarchical caching engines such as FlexGen~\cite{sheng2023flexgen}, CachedAttention~\cite{gao2024cachedattention}, LMCache~\cite{cheng2025lmcache}, and SGLang-HiCache~\cite{zheng2024sglang} offload inactive KV caches to host memory or storage to avoid multi-turn recomputation.
Strata~\cite{xie2026strata} eliminates paged I/O fragmentation through GPU-assisted layout remapping and hides loading delays with cache-aware scheduling, while DirectKV~\cite{luo2026directkv} streams dense KV directly across coherent NVLink-C2C links without staging buffers.
Because attention remains dense, however, prefix hits in hierarchical caches must still bulk-reload entire historical KV contexts back into GPU HBM and trigger evictions under high concurrency, whereas zero-copy dense streaming saturates commodity PCIe links.
\sys avoids bulk HBM reloads during multi-turn prefill by streaming cached host prefixes layer by layer in place, and bounds decode HBM residency to a small fixed working set.

\para{Dynamic sparse KV offloading}
Dynamic sparse offloading systems keep full KV in host DRAM and fetch only selected tokens during decode, as in InfiniGen~\cite{lee2024infinigen} and ShadowKV~\cite{sun2024shadowkv}, yet cold per-step PCIe transfers and CPU-side control break static CUDA Graphs.
Most closely related on the runtime side, ECHO~\cite{liu2026echo} executes dynamic KV cache eviction and recall entirely inside GPU graphs and fuses score-predicted lossless prefetching into indexer kernels.
However, ECHO targets native sparse-attention models co-trained with built-in indexers such as DSA, scans the full index at every decode step, and does not address zero-eviction multi-turn host prefix reuse or prefill-decode interference.
\sys brings lossless sparse demand paging to unmodified frozen models, combining \mbox{Dynamic-$\tau$} scan skipping and a zero-writeback Clock hot cache inside one CUDA Graph alongside in-place prefix streaming and layer-sliced Dual-SLO scheduling.

\para{Orthogonal KV compression and serving architectures}
Per-token quantization methods such as KIVI~\cite{liu2024kivi}, KVQuant~\cite{hooper2024kvquant}, and CacheGen~\cite{liu2024cachegen}, together with latent architectures such as MLA~\cite{deepseekai2024deepseekv2}, shrink per-token byte size but still retain and scan all historical tokens linearly with context length during decode.
Because \sys cuts the number of active tokens instead of compressing KV values, it composes directly with quantized KV pages and maps naturally onto MLA's split between position-free latent vectors and decoupled RoPE keys.
At the engine and cluster level, vLLM~\cite{kwon2023pagedattention}, SGLang~\cite{zheng2024sglang}, and Sarathi-Serve~\cite{agrawal2024sarathiserve} optimize HBM paging, prefix trees, and chunked prefill, while DistServe~\cite{zhong2024distserve}, LoongServe~\cite{wu2024loongserve}, and Mooncake~\cite{qin2025mooncake} disaggregate or distribute execution across nodes.
\sys complements these architectures within each node and can plug into disaggregated clusters by sending only its compact routing index from prefill to decode workers while serving sparse misses from shared memory pools.

\section{Conclusion}
\label{sec:conclusion}

\sys co-designs learned sparse retrieval on frozen models with a tiered demand-paging runtime to overcome both GPU HBM capacity limits and PCIe bandwidth bottlenecks without losing multi-turn accuracy.
Position-decoupled routing with layer budgets, tail value compensation, and \mbox{Dynamic-$\tau$} gating shrinks active working sets to a fixed budget, enabling clean HBM hot caching, single-graph demand decode without CPU synchronization, and zero-eviction layer-sliced prefill.
Experiments across full-attention dense, hybrid, and MoE models show that \sys matches Full-KV generation quality while delivering multi-fold gains in multi-turn request throughput and Dual-SLO goodput.
By decoupling concurrent session capacity from scarce GPU HBM, \sys turns commodity host DRAM into a lossless working memory tier for long-horizon interactive and agentic serving.

\begingroup
\small
\bibliographystyle{plainnat}
\bibliography{references}

@article{su2024roformer,
  author    = {Su, Jianlin and Ahmed, Murtadha and Lu, Yu and Pan, Shengfeng and Bo, Wen and Liu, Yunfeng},
  title     = {{RoFormer}: Enhanced Transformer with Rotary Position Embedding},
  journal   = {Neurocomputing},
  volume    = {568},
  pages     = {127063},
  year      = {2024}
}

@inproceedings{tang2024quest,
  author    = {Tang, Jiaming and Zhao, Yilong and Zhu, Kan and Xiao, Guangxuan and Kasikci, Baris and Han, Song},
  title     = {{Quest}: Query-Aware Sparsity for Efficient Long-Context {LLM} Inference},
  booktitle = {Proceedings of the International Conference on Machine Learning (ICML)},
  year      = {2024}
}

@article{deepseek2025v32,
  author    = {{DeepSeek-AI}},
  title     = {{DeepSeek-V3.2}: Pushing the Frontier of Open Large Language Models},
  journal   = {arXiv preprint arXiv:2512.02556},
  year      = {2025}
}

@inproceedings{ainslie2023gqa,
  author    = {Ainslie, Joshua and Lee-Thorp, James and de Jong, Michiel and Zemlyanskiy, Yury and Lebr{\'o}n, Federico and Sanghai, Sumit},
  title     = {{GQA}: Training Generalized Multi-Query Transformer Models from Multi-Head Checkpoints},
  booktitle = {Proceedings of the Conference on Empirical Methods in Natural Language Processing (EMNLP)},
  year      = {2023}
}

@inproceedings{xiao2024streamingllm,
  author    = {Xiao, Guangxuan and Tian, Yuandong and Chen, Beidi and Han, Song and Lewis, Mike},
  title     = {Efficient Streaming Language Models with Attention Sinks},
  booktitle = {Proceedings of the International Conference on Learning Representations (ICLR)},
  year      = {2024}
}

@inproceedings{kwon2023pagedattention,
  author    = {Kwon, Woosuk and Li, Zhuohan and Zhuang, Siyuan and Sheng, Ying and Zheng, Lianmin and Yu, Cody Hao and Gonzalez, Joseph E. and Zhang, Hao and Stoica, Ion},
  title     = {Efficient Memory Management for Large Language Model Serving with {PagedAttention}},
  booktitle = {Proceedings of the ACM Symposium on Operating Systems Principles (SOSP)},
  pages     = {611--626},
  year      = {2023}
}

@inproceedings{agrawal2024sarathiserve,
  author    = {Agrawal, Amey and Kedia, Nitin and Panwar, Ashish and Mohan, Jayashree and Kwatra, Nipun and Gulavani, Bhargav S. and Tumanov, Alexey and Ramjee, Ramachandran},
  title     = {Taming Throughput-Latency Tradeoff in {LLM} Inference with {Sarathi-Serve}},
  booktitle = {Proceedings of the USENIX Symposium on Operating Systems Design and Implementation (OSDI)},
  pages     = {117--133},
  year      = {2024}
}

@inproceedings{zheng2024sglang,
  author    = {Zheng, Lianmin and Yin, Liangsheng and Xie, Zhiqiang and Sun, Chuyue and Huang, Jeff and Yu, Cody Hao and Cao, Shiyi and Kozyrakis, Christos and Stoica, Ion and Gonzalez, Joseph E. and Barrett, Clark and Sheng, Ying},
  title     = {{SGLang}: Efficient Execution of Structured Language Model Programs},
  booktitle = {Advances in Neural Information Processing Systems (NeurIPS)},
  volume    = {37},
  year      = {2024}
}

@inproceedings{qin2025mooncake,
  author    = {Qin, Ruoyu and Li, Zheming and He, Weiran and Cui, Jialei and Ren, Feng and Zhang, Mingxing and Wu, Yongwei and Zheng, Weimin and Xu, Xinran},
  title     = {{Mooncake}: Trading More Storage for Less Computation --- A {KVCache}-centric Architecture for Serving {LLM} Chatbot},
  booktitle = {Proceedings of the USENIX Conference on File and Storage Technologies (FAST)},
  pages     = {155--170},
  year      = {2025}
}

@article{cheng2025lmcache,
  author    = {Cheng, Yihua and Liu, Yuhan and Yao, Jiayi and An, Yuwei and Chen, Xiaokun and Feng, Shaoting and Huang, Yuyang and Shen, Samuel and Du, Kuntai and Jiang, Junchen},
  title     = {{LMCache}: An Efficient {KV} Cache Layer for Enterprise-Scale {LLM} Inference},
  journal   = {arXiv preprint arXiv:2510.09665},
  year      = {2025}
}

@inproceedings{lee2024infinigen,
  author    = {Lee, Wonbeom and Lee, Jungi and Seo, Junghwan and Sim, Jaewoong},
  title     = {{InfiniGen}: Efficient Generative Inference of Large Language Models with Dynamic {KV} Cache Management},
  booktitle = {Proceedings of the USENIX Symposium on Operating Systems Design and Implementation (OSDI)},
  pages     = {155--172},
  year      = {2024}
}

@inproceedings{ruan2020aifm,
  author    = {Ruan, Zhenyuan and Schwarzkopf, Malte and Aguilera, Marcos K. and Belay, Adam},
  title     = {{AIFM}: High-Performance, Application-Integrated Far Memory},
  booktitle = {Proceedings of the USENIX Symposium on Operating Systems Design and Implementation (OSDI)},
  pages     = {315--332},
  year      = {2020}
}

@inproceedings{shah2024flashattention3,
  author    = {Shah, Jay and Bikshandi, Ganesh and Zhang, Ying and Thakkar, Vijay and Ramani, Pradeep and Dao, Tri},
  title     = {{FlashAttention-3}: Fast and Accurate Attention with Asynchrony and Low-precision},
  booktitle = {Advances in Neural Information Processing Systems (NeurIPS)},
  volume    = {37},
  year      = {2024}
}

@inproceedings{gloeckle2024mtp,
  author    = {Gloeckle, Fabian and Youbi Idrissi, Badr and Rozi{\`e}re, Baptiste and Lopez-Paz, David and Synnaeve, Gabriel},
  title     = {Better \& Faster Large Language Models via Multi-token Prediction},
  booktitle = {Proceedings of the International Conference on Machine Learning (ICML)},
  pages     = {15706--15734},
  year      = {2024}
}

@inproceedings{yang2025gated,
  author    = {Yang, Songlin and Kautz, Jan and Hatamizadeh, Ali},
  title     = {Gated Delta Networks: Improving {Mamba2} with Delta Rule},
  booktitle = {Proceedings of the International Conference on Learning Representations (ICLR)},
  year      = {2025}
}

@inproceedings{paszke2019pytorch,
  author    = {Paszke, Adam and Gross, Sam and Massa, Francisco and Lerer, Adam and Bradbury, James and Chanan, Gregory and Killeen, Trevor and Lin, Zeming and Gimelshein, Natalia and Antiga, Luca and Desmaison, Alban and Kopf, Andreas and Yang, Edward and DeVito, Zachary and Raison, Martin and Tejani, Alykhan and Chilamkurthy, Sasank and Steiner, Benoit and Fang, Lu and Bai, Junjie and Chintala, Soumith},
  title     = {{PyTorch}: An Imperative Style, High-Performance Deep Learning Library},
  booktitle = {Advances in Neural Information Processing Systems (NeurIPS)},
  volume    = {32},
  year      = {2019}
}

@inproceedings{tillet2019triton,
  author    = {Tillet, Philippe and Kung, H. T. and Cox, David},
  title     = {{Triton}: An Intermediate Language and Compiler for Tiled Neural Network Computations},
  booktitle = {Proceedings of the ACM SIGPLAN International Workshop on Machine Learning and Programming Languages (MAPL)},
  pages     = {10--19},
  year      = {2019}
}

@article{sun2024shadowkv,
  author    = {Sun, Hanshi and Chang, Li-Wen and Bao, Wenlei and Zheng, Size and Zheng, Ningxin and Liu, Xin and Dong, Harry and Chi, Yuejie and Chen, Beidi},
  title     = {{ShadowKV}: {KV} Cache in Shadows for High-Throughput Long-Context {LLM} Inference},
  journal   = {arXiv preprint arXiv:2410.21465},
  year      = {2024}
}

@article{gao2025seerattentionr,
  author    = {Gao, Yizhao and Guo, Shuming and Cao, Shijie and Xia, Yuqing and Cheng, Yu and Wang, Lei and Ma, Lingxiao and Sun, Yutao and Ye, Tianzhu and Dong, Li and So, Hayden Kwok-Hay and Hua, Yu and Cao, Ting and Yang, Fan and Yang, Mao},
  title     = {{SeerAttention-R}: Sparse Attention Adaptation for Long Reasoning},
  journal   = {arXiv preprint arXiv:2506.08889},
  year      = {2025}
}

@article{devoto2025expected,
  author    = {Devoto, Alessio and Jeblick, Maximilian and J{\'e}gou, Simon},
  title     = {Expected Attention: {KV} Cache Compression by Estimating Attention from Future Queries Distribution},
  journal   = {arXiv preprint arXiv:2510.00636},
  year      = {2025}
}

@inproceedings{feng2025adakv,
  author    = {Feng, Yuan and Lv, Junlin and Cao, Yukun and Xie, Xike and Zhou, S. Kevin},
  title     = {{Ada-KV}: Optimizing {KV} Cache Eviction by Adaptive Budget Allocation for Efficient {LLM} Inference},
  booktitle = {Advances in Neural Information Processing Systems (NeurIPS)},
  year      = {2025}
}

@inproceedings{li2024snapkv,
  author    = {Li, Yuhong and Huang, Yingbing and Yang, Bowen and Venkitesh, Bharat and Locatelli, Acyr and Ye, Hanchen and Cai, Tianle and Lewis, Patrick and Chen, Deming},
  title     = {{SnapKV}: {LLM} Knows What You are Looking for Before Generation},
  booktitle = {Advances in Neural Information Processing Systems (NeurIPS)},
  volume    = {37},
  year      = {2024}
}

@inproceedings{hsieh2024ruler,
  author    = {Hsieh, Cheng-Ping and Sun, Simeng and Kriman, Samuel and Acharya, Shantanu and Rekesh, Dima and Jia, Fei and Zhang, Yang and Ginsburg, Boris},
  title     = {{RULER}: What's the Real Context Size of Your Long-Context Language Models?},
  booktitle = {First Conference on Language Modeling (COLM)},
  year      = {2024}
}

@inproceedings{jimenez2024swebench,
  author    = {Jimenez, Carlos E. and Yang, John and Wettig, Alexander and Yao, Shunyu and Pei, Kexin and Press, Ofir and Narasimhan, Karthik R.},
  title     = {{SWE-bench}: Can Language Models Resolve Real-World {GitHub} Issues?},
  booktitle = {Proceedings of the International Conference on Learning Representations (ICLR)},
  year      = {2024}
}

@article{patil2024bfcl,
  author    = {Patil, Shishir G. and Mao, Huanzhi and Yan, Fanjia and Ji, Charlie Cheng-Jie and Suresh, Vishnu and Stoica, Ion and Gonzalez, Joseph E.},
  title     = {The {Berkeley} Function Calling Leaderboard ({BFCL}): From Tool Use to Agentic Evaluation of Large Language Models},
  journal   = {arXiv preprint arXiv:2402.05162},
  year      = {2024}
}

@article{yang2024doublesparse,
  author    = {Yang, Shuo and Sheng, Ying and Gonzalez, Joseph E. and Stoica, Ion and Zheng, Lianmin},
  title     = {Post-Training Sparse Attention with Double Sparsity},
  journal   = {arXiv preprint arXiv:2408.07092},
  year      = {2024}
}

@inproceedings{zhang2023h2o,
  author    = {Zhang, Zhenyu and Sheng, Ying and Zhou, Tianyi and Chen, Tianlong and Zheng, Lianmin and Cai, Ruisi and Song, Zhao and Tian, Yuandong and R{\'e}, Christopher and Barrett, Clark and Wang, Zhangyang and Chen, Beidi},
  title     = {{H2O}: Heavy-Hitter Oracle for Efficient Generative Inference of Large Language Models},
  booktitle = {Advances in Neural Information Processing Systems (NeurIPS)},
  volume    = {36},
  year      = {2023}
}

@inproceedings{chen2024magicpig,
  author    = {Chen, Zhuoming and Sadhukhan, Ranajoy and Ye, Zihao and Zhou, Yang and Zhang, Jianyu and Nolte, Niklas and Tian, Yuandong and Douze, Matthijs and Bottou, Leon and Jia, Zhihao and Chen, Beidi},
  title     = {{MagicPIG}: {LSH} Sampling for Efficient {LLM} Generation},
  booktitle = {Proceedings of the International Conference on Learning Representations (ICLR)},
  year      = {2025}
}

@inproceedings{yuan2025nsa,
  author    = {Yuan, Jingyang and Gao, Huazuo and Dai, Damai and Luo, Junyu and Zhao, Liang and Zhang, Zhengyan and Xie, Zhenda and Wei, Y. X. and Wang, Lean and Xiao, Zhiping and Wang, Yuqing and Ruan, Chong and Zhang, Ming and Liang, Wenfeng and Zeng, Wangding},
  title     = {Native Sparse Attention: Hardware-Aligned and Natively Trainable Sparse Attention},
  booktitle = {Proceedings of the Annual Meeting of the Association for Computational Linguistics (ACL)},
  year      = {2025}
}

@inproceedings{liu2024kivi,
  author    = {Liu, Zirui and Yuan, Jiayi and Jin, Hongye and Zhong, Shaochen and Xu, Zhaozhuo and Braverman, Vladimir and Chen, Beidi and Hu, Xia},
  title     = {{KIVI}: A Tuning-Free Asymmetric 2bit Quantization for {KV} Cache},
  booktitle = {Proceedings of the International Conference on Machine Learning (ICML)},
  pages     = {32332--32344},
  year      = {2024}
}

@inproceedings{hooper2024kvquant,
  author    = {Hooper, Coleman and Kim, Sehoon and Mohammadzadeh, Hiva and Mahoney, Michael W. and Shao, Yakun Sophia and Keutzer, Kurt and Gholami, Amir},
  title     = {{KVQuant}: Towards 10 Million Context Length {LLM} Inference with {KV} Cache Quantization},
  booktitle = {Advances in Neural Information Processing Systems (NeurIPS)},
  volume    = {37},
  pages     = {1270--1303},
  year      = {2024}
}

@inproceedings{liu2024cachegen,
  author    = {Liu, Yuhan and Li, Hanchen and Cheng, Yihua and Ray, Siddhant and Huang, Yuyang and Zhang, Qizheng and Du, Kuntai and Yao, Jiayi and Lu, Shan and Ananthanarayanan, Ganesh and Maire, Michael and Hoffmann, Henry and Holtzman, Ari and Jiang, Junchen},
  title     = {{CacheGen}: {KV} Cache Compression and Streaming for Fast Large Language Model Serving},
  booktitle = {Proceedings of the ACM SIGCOMM Conference},
  pages     = {38--56},
  year      = {2024}
}

@article{deepseekai2024deepseekv2,
  author    = {{DeepSeek-AI}},
  title     = {{DeepSeek-V2}: A Strong, Economical, and Efficient Mixture-of-Experts Language Model},
  journal   = {arXiv preprint arXiv:2405.04434},
  year      = {2024}
}

@inproceedings{zhong2024distserve,
  author    = {Zhong, Yinmin and Liu, Shengyu and Chen, Junda and Hu, Jianbo and Zhu, Yibo and Liu, Xuanzhe and Jin, Xin and Zhang, Hao},
  title     = {{DistServe}: Disaggregating Prefill and Decoding for Goodput-optimized Large Language Model Serving},
  booktitle = {Proceedings of the USENIX Symposium on Operating Systems Design and Implementation (OSDI)},
  pages     = {193--210},
  year      = {2024}
}

@inproceedings{wu2024loongserve,
  author    = {Wu, Bingyang and Liu, Shengyu and Zhong, Yinmin and Sun, Peng and Liu, Xuanzhe and Jin, Xin},
  title     = {{LoongServe}: Efficiently Serving Long-Context Large Language Models with Elastic Sequence Parallelism},
  booktitle = {Proceedings of the ACM Symposium on Operating Systems Principles (SOSP)},
  pages     = {640--654},
  year      = {2024}
}

@inproceedings{sheng2023flexgen,
  author    = {Sheng, Ying and Zheng, Lianmin and Yuan, Binhang and Li, Zhuohan and Ryabinin, Max and Chen, Beidi and Liang, Percy and R{\'e}, Christopher and Stoica, Ion and Zhang, Ce},
  title     = {{FlexGen}: High-Throughput Generative Inference of Large Language Models with a Single {GPU}},
  booktitle = {Proceedings of the International Conference on Machine Learning (ICML)},
  pages     = {31094--31116},
  year      = {2023}
}

@inproceedings{gao2024cachedattention,
  author    = {Gao, Bin and He, Zhuomin and Sharma, Puru and Kang, Qingxuan and Jevdjic, Djordje and Deng, Junbo and Yang, Xingkun and Yu, Zhou and Zuo, Pengfei},
  title     = {Cost-Efficient Large Language Model Serving for Multi-turn Conversations with {CachedAttention}},
  booktitle = {Proceedings of the USENIX Annual Technical Conference (ATC)},
  pages     = {111--126},
  year      = {2024}
}

@article{fei2026layerwise,
  author    = {Fei, Chao and Liang, Kaihua and Hu, Hanzhi and Guo, Hongcheng and Weng, Jian and Canini, Marco and Kalnis, Panos},
  title     = {Exploring a Layer-Wise Design Space for {KV} Cache Eviction},
  journal   = {arXiv preprint arXiv:2606.15157},
  year      = {2026}
}

@inproceedings{liu2026echo,
  author    = {Liu, Guangda and Chen, Wenhao and Li, Chengwei and Ning, Zhenyu and Lin, Jing and Yao, Yiwu and Chen, Quan and Sun, Shixuan and Zhao, Jieru and Guo, Minyi},
  title     = {{ECHO}: Efficient {KV} Cache Offloading with Lossless Prefetching for Serving Native Sparse Attention {LLMs}},
  booktitle = {Proceedings of the USENIX Symposium on Operating Systems Design and Implementation (OSDI)},
  year      = {2026}
}

@inproceedings{xie2026strata,
  author    = {Xie, Zhiqiang and Xu, Ziyi and Zhao, Mark and An, Yuwei and Mailthody, Vikram Sharma and Mahlke, Scott and Garland, Michael and Kozyrakis, Christos},
  title     = {{Strata}: Hierarchical Context Caching for Long Context Language Model Serving},
  booktitle = {Proceedings of the USENIX Symposium on Operating Systems Design and Implementation (OSDI)},
  year      = {2026}
}

@inproceedings{luo2026directkv,
  author    = {Luo, Shutian and Shen, Haiying},
  title     = {No Buffer, No Bottleneck: Efficient Zero-Copy {KV} Cache Offloading for Long-Context {LLMs}},
  booktitle = {Proceedings of the USENIX Symposium on Operating Systems Design and Implementation (OSDI)},
  year      = {2026}
}
\endgroup

\end{document}